\documentclass[sigconf,nonacm]{aamas}

\usepackage{balance} 

\setcopyright{none}
\acmConference[AAMAS 2027]{AAMAS 2027}{May 3--7, 2027}{Hanoi, Vietnam}

\title[Neuro-Symbolic LLM Agents for Social Deduction Games]{Neuro-Symbolic LLM Agents for Social Deduction Games: Belief Tracking under Deception}

\author{Chenyuan Zhang}
\authornote{Chenyuan Zhang and Haochong Luo contributed equally to this work and are co-first authors.}
\affiliation{\institution{Monash University}\city{Melbourne}\country{Australia}}
\author{Haochong Luo}
\authornotemark[1]
\affiliation{\institution{The University of Melbourne}\city{Melbourne}\country{Australia}}
\author{Guang Hu}
\affiliation{\institution{The University of Melbourne}\city{Melbourne}\country{Australia}}
\author{Hamid Rezatofighi}
\affiliation{\institution{Monash University}\city{Melbourne}\country{Australia}}
\author{Buser Say}
\affiliation{\institution{Monash University}\city{Melbourne}\country{Australia}}
\author{Mor Vered}
\affiliation{\institution{Monash University}\city{Melbourne}\country{Australia}}

\begin{abstract}
Social deduction games demand reasoning and decision-making under uncertainty and deception. Existing LLM-based and neuro-symbolic agents track beliefs over hidden roles, but they select actions by prompting, heuristics, or policies trained for a single game rather than by planning over their beliefs. We formulate these games as Partially Observable Stochastic Games. Taking the perspective of a single controlled agent with opponent models of the others, we reduce the problem to a POMDP over the hidden roles, in which the agent plans over its beliefs. This yields, to our knowledge, the first principled way to integrate LLMs with symbolic reasoning in social deduction games for both inference and action selection. An LLM supplies the likelihood of each opponent's actions, a symbolic tracker turns it into an explicit posterior over roles, and the same likelihood drives the planner that selects information-gathering actions. Across games, a Bayesian profile of each player adapts this opponent model to recurring opponents. We evaluate the agent on two social deduction games, Tofu Kingdom and The Resistance. It outperforms LLM-only and neuro-symbolic baselines, and belief-guided planning selects better actions than an LLM given the same belief. The cross-game profiles bring large further gains.
\end{abstract}


\begin{document}




\maketitle
\begin{center}\small Accepted to AAMAS 2027. Author preprint.\end{center}


\section{Introduction}
Imagine arriving at a party where everyone except you knows which guest is the host. Some guests answer you honestly, while others enjoy pointing newcomers to the wrong person. With only a few questions, you must decide whom to ask and what to ask, and work out the host from answers that may be false. The next time you meet the same guests, you also know better whom to trust.

As this example illustrates, people often need to infer hidden information from limited and potentially deceptive signals, and to act on these beliefs to gather the evidence. Social deduction games provide a controlled testbed for studying this combination of reasoning and decision-making under uncertainty and deception. In games such as Avalon and Werewolf, players are assigned hidden roles with competing objectives, and some players lie to achieve them. Tofu Kingdom, our main testbed, is a game version of this party. The well-defined rules and discrete structure of such games enable controlled experimentation while preserving the core challenge of strategic reasoning in deceptive multi-agent environments.

Despite growing interest in neuro-symbolic agents for social deduction games \cite{Rahimirad2025BayesianSD, Xu2025CSP4SDGCA}, existing methods typically treat belief as an auxiliary inference module. They maintain beliefs over hidden roles, yet action selection is often performed independently, through prompting, task-specific rules, or policies trained for a single game. This separation matters because the value of an action depends not only on its immediate effect but also on how it changes the agent's uncertainty about the hidden information. Asking a question, making an accusation, or revealing information can all serve as information-gathering actions whose primary value lies in reducing uncertainty and improving future decisions.

To address this gap, we formulate social deduction games as Partially Observable Stochastic Games (POSGs) and take the perspective of a single controlled agent. The agent maintains a belief over the hidden roles of others and an opponent model that both supplies the likelihood for updating this belief and predicts opponents' actions during planning. Given the opponent models, the agent plans in a POMDP over the latent roles, so information-gathering actions are chosen naturally when reducing uncertainty improves future outcomes. We take a neuro-symbolic approach. Instead of using an LLM as the decision maker, we use it as a commonsense likelihood model of opponent behavior \cite{guo2023suspicion, yu-etal-2025-llm}, conditioned on each role assignment in the symbolic belief. This single likelihood drives both belief updating and belief-space planning. The LLM needs only the game rules to judge how players are likely to act, so the agent can play a new game without a hand-designed opponent model. The same framework extends naturally across games, a setting that existing agents either ignore or handle with language notes about other players \cite{yu-etal-2025-llm, lan2024llm}. We treat each player's strategy as a persistent hidden variable and maintain a Bayesian behavioral profile of it. The profile is updated from observed play and from the true roles revealed after each game. Like the newcomer at the party, the agent thus specializes to recurring opponents over time.

To summarize, our contributions are as follows: \textbf{(i)}~a decision-theoretic framework that formulates social deduction as a POSG and casts the controlled player as a belief-space POMDP planner over the hidden roles, unifying role inference, opponent modeling and action selection; \textbf{(ii)} a neuro-symbolic agent that tracks a symbolic belief over hidden roles and uses an LLM as a commonsense opponent model whose single likelihood drives both the belief update and belief-space planning; \textbf{(iii)} an extension of the framework to recurring opponents, with per-player profiles updated from the roles revealed after each game; and \textbf{(iv)} an evaluation on two social deduction games, \textit{Tofu Kingdom} and \textit{The Resistance}, where our agent outperforms LLM-only and neuro-symbolic baselines and the cross-game profiles bring large further gains.

\section{Related Work}

Early work approached social deduction games using symbolic or neuro-symbolic methods. Eger and Martens \cite{10.5555/3505326.3505331,10.5555/3505378.3505382} developed a Dynamic Epistemic Logic reasoning system for the \textit{One Night Ultimate Werewolf} game. It represents game states as Kripke models and actions as epistemic updates over possible worlds. Subsequently, DeepRole \cite{10.5555/3454287.3454400} combined counterfactual regret minimization with deep value networks and deductive reasoning over role assignments to play \textit{Avalon}. However, it is trained for a single game, and its communication is restricted to structured voting actions. 

More recently, the rapid progress of large language models (LLMs) has shifted attention toward LLM-based agents for social deduction games. One approach uses LLMs directly as game-playing agents. In AvalonBench \cite{Light2023AvalonBenchEL}, the authors evaluate GPT-3.5 on Avalon and show that prompting alone is insufficient for strategic deception. ReCon \cite{Wang2023AvalonsGO} introduces structured multi-stage prompting for perspective taking, but its reasoning remains internal to the LLM and is not explicitly checked for logical consistency. DVM \cite{zhang2025dvm} combines a fine-tuned LLM that predicts other players' roles with a decision policy trained by reinforcement learning, so that a Werewolf agent can play at a specified win rate. Its role predictions stay in natural language rather than forming an explicit belief, and its policy is trained offline for a single game. Xu et al. \cite{xu2024language} similarly prompt an LLM to deduce hidden roles and propose candidate actions in Werewolf, and train a policy with population-based reinforcement learning to choose among them. 

To address these limitations, a second line of work combines LLMs with symbolic belief inference, as part of a broader effort to augment language models with explicit structure\cite{10.24963/ijcai.2025/1195}. For example, GRAIL \cite{Rahimirad2025BayesianSD} externalizes belief tracking through a factor graph in Avalon, and DEL-ToM \cite{wu-etal-2025-del} scales theory-of-mind reasoning through dynamic epistemic logic. CSP4SDG \cite{Xu2025CSP4SDGCA} maps game events and dialogue to probabilistic constraints. Hard constraints prune impossible role assignments, and soft constraints weighted by information gain score the remaining ones, which yields an interpretable posterior over roles. However, these methods primarily focus on improving belief inference, without jointly optimizing strategic action selection. Our symbolic agents apply the same hard-constraint pruning. We use GRAIL as our neuro-symbolic baseline because it is a complete game-playing agent. CSP4SDG and DEL-ToM perform inference but do not select game actions.

A complementary line of work uses LLMs to model opponents rather than to act directly. Suspicion-Agent \cite{guo2023suspicion} equips GPT-4 with theory-of-mind reasoning to model and adapt to opponents in imperfect-information games such as Leduc Hold'em. EMO \cite{yu-etal-2025-llm} builds an explicit LLM-based model of each opponent and refines it through feedback. LLM-based Werewolf agents similarly use theory of mind to reason about other players \cite{Zhang2025MultiMindEW}. These results show that language models carry useful commonsense priors about how strategic agents behave, which motivates our use of an LLM as the opponent model. However, these agents do not couple the LLM with an explicit belief tracker or a belief-space planner. We use EMO as our LLM-based baseline because it is a recent and representative method of this line. Outside social deduction, language models have proven effective as likelihoods for Bayesian inference over mental states \cite{jin2024mmtom, zhang2025autotom}, and expected information gain under an LLM's predictions selects informative questions \cite{hu2024uot, choudhury2026bedllm}. In these settings, however, the agents being modeled are not trying to mislead.

LLM agents that learn across games revise their strategies in natural language, as in the experience-learning module of Lan et al. \cite{lan2024llm} in Avalon. They do not maintain a calibrated posterior over each player. Bayesian type-based methods keep exactly such a posterior over hypothesized opponent behaviors and plan against it \cite{albrecht2013hba, albrecht2018survey}. They can complete a task even when the hypothesized types are inaccurate \cite{albrecht2016belief}. In poker, Bayes' Bluff \cite{southey2005bayes} learns this kind of posterior from observed play, including the cards revealed at showdown. Social deduction offers a similar signal, since every game ends by revealing the roles. Our cross-game profile uses it to supervise a posterior over types that includes an LLM.

Despite these advances, existing social deduction agents largely treat belief inference, opponent modeling, and action selection as separate components, or learn the action policy for a single game with reinforcement learning \cite{zhang2025dvm, xu2024language}. Our agent connects them through a single LLM opponent model. This model updates an explicit belief over roles and predicts opponents' actions during planning, without game-specific training. Per-player profiles adapt it to recurring opponents. To the best of our knowledge, ours is the first social deduction agent in which one LLM opponent model drives both the belief update and belief-space action selection.

\section{Framework}
\label{sec:framework}

This section formalizes social deduction from the perspective of a single controlled agent. We first model the game as a POSG, then show that fixed opponent models reduce it to a POMDP over the hidden roles. We then derive belief-space planning and finally relax the fixed opponent models with persistent strategy profiles.

\subsection{Modeling Social Deduction Games as Partially Observable Stochastic Games}

We model a social deduction game as a Partially Observable Stochastic Game (POSG) under two assumptions: (1) players are assigned secret roles, which constitute the only hidden information, while all actions and game states are publicly observable; (2) the game is turn-based. These assumptions pertain to a broad class of social deduction games. They extend directly to simultaneous public moves such as votes, whose likelihoods multiply. They also cover secret moves with public effects, such as mission cards, which enter through the transition (Section~\ref{sec:resistance}). They let us focus on the fundamental problem of belief reasoning under uncertainty without introducing orthogonal complexities.

Formally, the game is defined as a tuple
\[
\mathcal{G} =
\big(
\mathcal{N},
\mathcal{S},
\{\mathcal{A}_i\}_{i\in\mathcal{N}},
\mathcal{T},
\{u_i\}_{i\in\mathcal{N}},
\rho,
T
\big),
\]
where $\mathcal{N}=\{1,\dots,n\}$ is the set of players and $T$ is a finite horizon of game. A state $s\in\mathcal{S}$ can be decomposed as $s=(r,c)$, where $r$ is the hidden role assignment and $c$ is the public game configuration. Roles are drawn from a finite set $\mathcal{R}$, and the assignment $r=(r_1,\dots,r_n)$ associates each player $i$ with a role $r_i\in\mathcal{R}$. Since only the role assignment is hidden, uncertainty arises solely from $r$, which is sampled from a prior distribution $\rho$ over the valid assignments. At each step $t<T$, a single player $j_t$ selects an action $a_t\in\mathcal{A}_{j_t}$. The state evolves according to the transition function $\mathcal{T}(s_{t+1}\mid s_t,a_t)$.

Each player observes all public actions and game information, together with any role information the rules reveal to it. Its observation is therefore a deterministic function of the state. At the horizon, each player receives a utility $u_i(s_T)$. A player's history $h_{i,t}$ is its observation sequence up to time $t$.

\subsection{Single-Agent POMDP with Fixed Opponent Models}

We control a single agent $i \in \mathcal{N}$ and seek its policy $\pi_i$, which acts without knowing the hidden role assignment $r$ and learns about it from what it observes.
Another source of uncertainty is how other players behave, which we summarize through an \emph{opponent model}. For each $j\neq i$, this is a policy $m_j(a_{j,t}\mid h_{j,t}, r)$, with the dependence on $r$ restricted to the role information available to player $j$.

Given fixed opponent models $m_{-i}=\{m_j\}_{j\neq i}$, the remaining players together with the game dynamics $\mathcal{T}$ form a stationary environment. The controlled agent therefore faces a POMDP whose uncertainty lies in the latent role assignment $r$. The agent maintains a belief $b_t(r)=\Pr(r\mid h_{i,t})$, initialized from the prior role distribution $b_0(r)=\rho(r)$. Each observed action $a_t$ has likelihood $m_{j_t}(a_t\mid h_{j_t,t}, r)$ under a candidate $r$. After observing $a_t$ and $c_{t+1}$, the belief follows a predict-correct filter:
\begin{equation}
b_{t+1}(r')
\;\propto\;
\sum_r
\mathcal{T}(r', c_{t+1} \mid r, c_t, a_t)\,
m_{j_t}(a_t \mid h_{j_t,t}, r)\,
b_t(r),
\label{eq:role-filter}
\end{equation}
where $\mathcal{T}$ is evaluated at the observed public configuration $c_{t+1}$, and we set $m_{j_t}\equiv 1$ on the agent's own turn. 

On its turn, the agent selects $\pi_i(h_{i,t})=\arg\max_{a_i\in\mathcal{A}_i} Q_i(h_{i,t},a_i)$, where $Q_i$ is the action-value function induced by the resulting POMDP. This formulation is agnostic to the opponent model, whose concrete instances we introduce later.

\subsection{Belief-Space Planning}

We now discuss how to calculate the action-value function $Q_i$. The belief $b_t$ together with the public configuration $c_t$ forms an information state $I_t=(c_t,b_t)$, a sufficient statistic for the agent's history. Given fixed opponent models, the agent faces a finite-horizon POMDP whose value function satisfies an expectimax recursion.

At the horizon, $V_T(I_T)=\sum_r b_T(r)\, u_i(c_T,r)$. For $t<T$, the agent maximizes over its own actions on its turn and averages over the acting opponent otherwise:
\begin{equation}
V_t(I_t)
=
\begin{cases}
\displaystyle
\max_{a\in\mathcal{A}_i}
\;
\mathbb{E}\!\left[
V_{t+1}(I_{t+1})
\mid a
\right],
&
j_t=i,
\\[1em]
\displaystyle
\mathbb{E}_{a\sim \bar m_{j_t}(\cdot\mid I_t)}
\!\left[
V_{t+1}(I_{t+1})
\right],
&
j_t\neq i,
\end{cases}
\label{eq:bellman}
\end{equation}
where $\bar m_j(a\mid I_t)=\mathbb{E}_{r\sim b_t}\!\left[m_j(a\mid h_{j,t},r)\right]$ is the belief-averaged opponent model. The next information state $I_{t+1}$ pairs the resulting public configuration $c_{t+1}$ with the belief update of Eq.~\eqref{eq:role-filter}. The distribution of $c_{t+1}$ follows $\mathcal{T}$ averaged over the current belief $b_t$.

This recursion captures the informational value of actions, which can be chosen for how they shape future beliefs about hidden roles, not only for their immediate payoff. We instantiate this recursion with one-step lookahead in both games (Sections~\ref{sec:question-selection} and~\ref{sec:resistance}).

On the agent's turn, the action-value function is $Q_i(I_t,a)=\mathbb{E}\!\left[V_{t+1}(I_{t+1})\mid a\right]$. The optimal policy is
\begin{equation}
\pi_i^\star(I_t)
=
\arg\max_{a\in\mathcal{A}_i}
Q_i(I_t,a).
\label{eq:opt-policy}
\end{equation}

The fixed opponent models also keep the problem tractable, because the agent never needs to reason about what its opponents believe about it. Such recursive reasoning, in which an opponent models the agent that models the opponent and so on, induces an unbounded hierarchy of beliefs. This hierarchy is a major source of intractability in general POSGs and Interactive-POMDPs \cite{gmytrasiewicz2005ipomdp, schwartz2022online}. By treating opponent policies as fixed predictive models, we truncate this hierarchy at the first level and obtain a tractable single-agent POMDP approximation of the underlying POSG.

\subsection{Relaxing Fixed Opponent Models}

So far the opponent models are fixed. In practice, two players with the same role may follow different strategies. For example, one may lie at random while another chooses the lie most likely to mislead. We therefore relax this assumption within the same POMDP framework. We associate each player $j$ with a persistent latent \emph{strategy profile} $\theta_j\in\Theta$ that captures recurring behavioral tendencies, so the opponent model becomes $m_j(a_{j,t}\mid h_{j,t},r;\theta_j)$. Treating $\theta=(\theta_j)_j$ as an additional hidden variable keeps the environment stationary given $\theta$, so the belief-space recursion still applies. Unlike the role assignment $r$, which is resampled every game, $\theta$ persists across games $g=1,2,\ldots$. The agent thus maintains a joint belief $b_t(\theta,r)$.

The joint belief follows the filter of Eq.~\eqref{eq:role-filter} with $\theta$ carried along:
\begin{equation}
\begin{aligned}
b_{t+1}(\theta,r')\;\propto{}&\sum_r \mathcal{T}(r', c_{t+1}\mid r, c_t, a_t;\theta)\\
&\times m_{j_t}\!\left(a_t\mid h_{j_t,t}, r;\theta_{j_t}\right) b_t(\theta,r),
\end{aligned}
\label{eq:joint-filter}
\end{equation}
and fixing $\theta$ to a single value recovers Eq.~\eqref{eq:role-filter}.

Within a single game, role effects and player-specific strategies are hard to separate. Social deduction games, however, reveal the true role assignment $r^{(g)\star}$ at the end of game $g$. Conditioning on it isolates the strategy profiles for a supervised Bayesian update
\begin{equation}
b_{\mathrm{post}}^{(g)}(\theta)
\;\propto\;
b_T\!\left(
\theta,
r^{(g)\star}
\right),
\label{eq:profile-update}
\end{equation}
and carry the resulting posterior forward as the prior for the next game, $b_0^{(g+1)}(\theta)=b_{\mathrm{post}}^{(g)}(\theta)$, while a new role assignment is drawn from $\rho$.
This yields a hierarchical filter. Within a game, the joint belief updates roles and profiles after every action. At the end of each game, the revealed roles sharpen the profile posterior that seeds the next game. As games accumulate, this posterior concentrates and role inference against recurring opponents improves.

\section{The Tofu Kingdom Game}
\begin{figure}
    \centering
    \includegraphics[width=\linewidth]{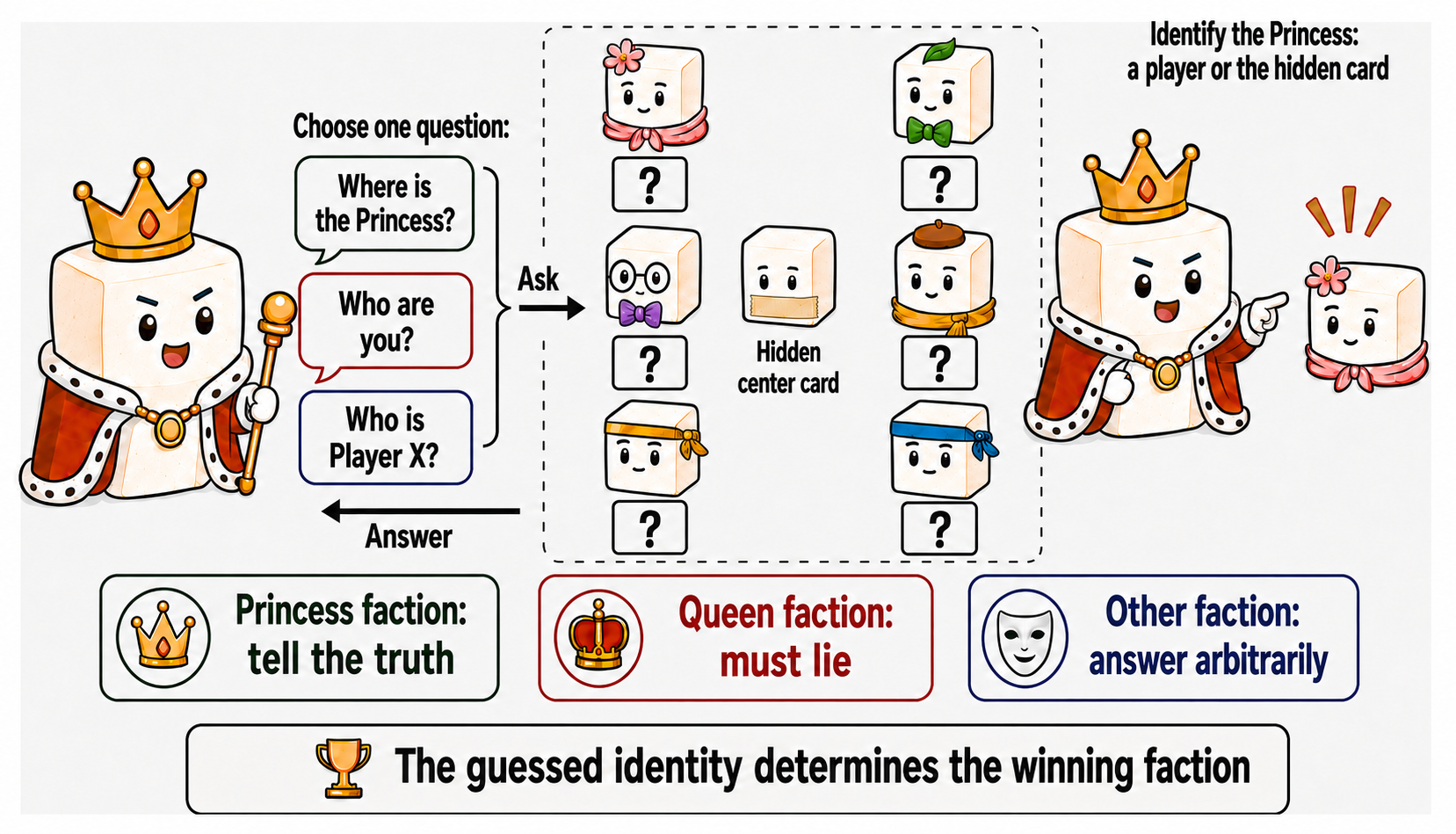}
    \caption{Overview of Tofu Kingdom. The Prince repeatedly chooses one question type (\emph{Where is the Princess?}, \emph{Who are you?}, or \emph{Who is Player $X$?}), asks a target player, and receives an answer constrained by that player's faction. His final guess of the Princess (right) determines the winning faction.}
    \label{fig:tofu}
    \Description{Cartoon illustration of one round of Tofu Kingdom with tofu-block characters. On the left, the crowned Prince picks one of three questions (Where is the Princess? Who are you? Who is Player X?) and asks it of one of six players whose roles are hidden. A face-down center card sits among the players, and an arrow returns the answer to the Prince. Three boxes below state the faction rules. The Princess faction tells the truth, the Queen faction must lie, and the Other faction answers arbitrarily. On the right, the Prince points at the character identified as the Princess, who may be a player or the hidden card. A banner at the bottom states that the guessed identity determines the winning faction.}
\end{figure}

Tofu Kingdom is a multiplayer social deduction game in which players take on hidden roles. Besides the Prince, our seven-player game uses seven roles in three factions, dealt to six players and a face-down center card. The Princess faction has the Princess and the Chef, the Queen faction has the Queen, the Minister, and the Guard, and the Other faction has the Maid and the Spy. The Prince questions every player once, asks one final question of any player, and then names the player or center card he believes is the Princess. The Prince and the Princess faction win if he names the Princess, the Queen faction wins if he names the Queen, and the Other faction wins otherwise. The rules also constrain how players answer, as Princess-faction players must always tell the truth, Queen-faction players must lie, and Other-faction players may answer freely. Figure~\ref{fig:tofu} illustrates a round of play.

We use Tofu Kingdom because it admits a clean decision-theoretic formulation. The Prince's utility depends only on the final role identification, while the game revolves entirely around information gathering under uncertainty and deception. This makes it an ideal testbed for evaluating role inference, opponent modeling, and belief-space planning.

\subsection{Tofu Kingdom as a POSG}

We instantiate the framework with the Prince as the controlled agent, $i=P$, and $\mathcal N=\{P,1,\ldots,n\}$. The hidden role assignment $r$ covers both the players' roles and the role of the center card, and its prior $\rho$ is uniform over the valid assignments. The public configuration $c_t$ is the game phase together with the transcript of past questions and answers. The Prince observes only $c_t$, whereas every non-Prince player also sees the full role assignment. The Prince is thus the only player facing uncertainty.

The Prince's action set $\mathcal{A}_P$ contains the questions and the final guess. Each question pairs a target player with a permitted question type, and the final guess names a candidate $x$ among the players and the center card. Each non-Prince player $j$ answers the current question with an action in $\mathcal{A}_j$. We treat each question $Q_t\in\mathcal{A}_P$ together with the answer $a_t\in\mathcal{A}_{j_t}$ of the questioned player $j_t$ as one step. The horizon is then $T=n+1$, one question per player plus the final question. The transition $\mathcal{T}$ is deterministic and simply appends $(Q_t,a_t)$ to the transcript in $c_t$. Utilities follow from the final guess according to the win conditions above, with $u_P(s_T)=1$ if the Prince names the Princess and $0$ otherwise. The opponent model $m_j(a_{j,t}\mid h_{j,t},r)$ is player $j$'s answer policy within its faction constraint. Since roles and strategy profiles stay fixed within a game and $\mathcal{T}$ only appends $(Q_t,a_t)$, the filters of Eq.~\eqref{eq:role-filter} and Eq.~\eqref{eq:joint-filter} reduce to likelihood reweighting, $b_{t+1}(\theta,r)\propto b_t(\theta,r)\,m_{j_t}(a_t\mid h_{j_t,t},r;\theta_{j_t})$.

\section{Within-Game Neuro-Symbolic Agent}

\begin{figure*}[t]
    \centering
    \includegraphics[width=\linewidth]{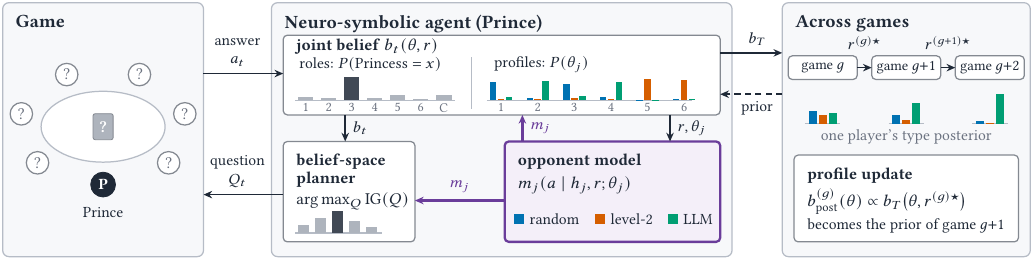}
    \caption{Overview of our approach. In the game (left), the Prince asks questions $Q_t$ and receives answers $a_t$ from players whose roles are hidden. Our neuro-symbolic agent (center) maintains a joint belief $b_t(\theta, r)$ over the hidden roles $r$ and each player's strategy profile $\theta_j$. The opponent model $m_j(a\mid h_j,r;\theta_j)$ gives the probability that player $j$ answers $a$ given the roles $r$, its profile $\theta_j$, and its history $h_j$, which includes the current question. This one likelihood drives both the Bayesian belief update and the belief-space planner, which asks the question with the highest information gain. Across games (right), the roles $r^{(g)\star}$ revealed after each game update the profiles, and the posterior becomes the prior of the next game.}
    \label{fig:overview}
    \Description{Three-panel diagram of our approach. The left panel, Game, shows six players with hidden roles and a face-down center card around a table, with the Prince, our agent, at the bottom. An arrow carries each answer from the game to the agent, and an arrow carries each question back. The center panel, Neuro-symbolic agent, has a joint belief box with a bar chart of the probability that each player or the center card is the Princess and, for each of six players, three bars for the random, level-2, and LLM strategy types. Below it, the opponent model box sends the same answer likelihood upward to the joint belief and leftward to the belief-space planner, which picks the question with the highest information gain. The right panel, Across games, shows games g, g+1, and g+2 linked by the roles revealed after each game, one player's type posterior sharpening toward the LLM type, and the profile update formula. A dashed arrow returns the updated profile to the agent as the prior for the next game.}
\end{figure*}

To verify our framework and support ablation studies, we construct a family of Prince agents by varying four design choices. These are within-game belief tracking, the opponent model, question selection, and the final guess, each detailed in the subsections below. Our baselines and our neuro-symbolic agent are combinations of these choices, summarized in Table~\ref{tab:agents}. Figure~\ref{fig:overview} presents our neuro-symbolic agent, which combines a belief tracker over hidden roles, an opponent model for the answer likelihood, and a belief-space planner for question selection. The non-Prince players use the answer strategies given later in this section.

\begin{table}[t]
\centering
\caption{Prince agents built from the four design choices.}
\label{tab:agents}
{\small
\begin{tabular}{lcccc}
\toprule
Agent & Belief & Opp.\ model & Questions & Guess \\
\midrule
LLM & no & --- & LLM & LLM \\
Symbolic & yes & Level 0/1/2 & info.\ gain & MAP \\
NeSy (IG) & yes & LLM & info.\ gain & MAP \\
NeSy (LLM) & yes & LLM & LLM & MAP \\
\bottomrule
\end{tabular}}
\end{table}

\subsection{Within-Game Belief Tracking}
The first design choice is whether the agent maintains an explicit belief over the hidden roles.

\noindent\textbf{Explicit belief.} We represent the Prince's epistemic state as a probabilistic Kripke frame \cite{Kripke1963-KRISCO}, a weighted set of possible worlds. Each world is a complete role assignment $r$ to the players and the center card, and the weights form the belief $b_t$. This design draws on epistemic-logic belief tracking for theory-of-mind reasoning \cite{wu-etal-2025-del} and on hybrid architectures that externalize belief inference to a probabilistic model \cite{Rahimirad2025BayesianSD}. With six players and the center card there are up to $7!=5040$ worlds, a large hypothesis space for a social deduction game. The agent tracks $b_t$ exactly over all of them, starting from the uniform prior $\rho$. At step $t$, after observing the answer $a_t$ to question $Q_t$, it reweights every world $r$ by Bayes' rule,
\begin{equation}
b_{t+1}(r)\propto P(a_t\mid r,Q_t)\,b_t(r),
\label{eq:world-update}
\end{equation}
where $b_t(r)$ is the belief on world $r$ from the previous step. 

\noindent\textbf{No belief.} The LLM baseline maintains no such belief and reasons directly over the observation history.

\subsection{Opponent Model}
\label{sec:opp-model}
The second design choice is the opponent model used to estimate the likelihood of players' answers. The update in Eq.~\eqref{eq:world-update} needs a likelihood $P(a\mid r,Q)$, the probability that the answering player produces $a$ in world $r$. This is the opponent model $m_{j_t}(a\mid h_{j_t,t},r)$ of Eq.~\eqref{eq:role-filter} with $Q$ appended to the history $h_{j_t,t}$. We describe it with a cognitive hierarchy \cite{10.1162/0033553041502225}.

\noindent\textbf{Level 0.} An opponent answers uniformly at random within its faction constraint. Let $K$ be the number of possible answers. The likelihood then puts probability $1$ on the truthful answer for the Princess faction, $1/(K-1)$ on each of the $K-1$ lies for the Queen faction, and $1/K$ on each of the $K$ answers for the Other faction.

\noindent\textbf{Levels 1 and 2.} A level-$k$ opponent gives the answer that best serves its faction against a Prince one level below. It maximizes $V_{\mathrm{Queen}}$ or $V_{\mathrm{Other}}$ in Eqs.~\eqref{eq:vqueen} and~\eqref{eq:vother}. The level-1 opponent targets a Prince that keeps every world consistent with the faction rules, and the level-2 opponent targets a Prince that assumes level-0 opponents. As a likelihood, such an opponent gives its best answer with probability $0.8$ and spreads the remaining $0.2$ uniformly over the answers its faction allows. These nested models follow the hierarchy of an Interactive POMDP \cite{gmytrasiewicz2005ipomdp} truncated at level 2. Each is therefore a fixed opponent model, and the Prince still solves the POMDP of Section~\ref{sec:framework}.

\noindent\textbf{LLM opponent model.} An LLM supplies $P(a\mid r,Q)$ inside the faction constraints, which stay hard. The LLM sees the question, the answerer's faction in $r$, and where the truthful answer points. The permitted answers fall into three classes, pointing at the Princess, at the Queen, or at another role. The LLM rates each class as likely, neutral, or unlikely to serve that faction and states a confidence. We map the ratings to weights $4{:}2{:}1$ and normalize them over the permitted answers. We then mix the result with the uniform distribution, keeping weight $0.3$, $0.6$, or $0.9$ on the ratings for low, medium, or high confidence. This captures strategic answering without an explicit level, and the bounded ordinal output keeps every likelihood well formed.

\subsection{Question Selection}
\label{sec:question-selection}
The third design choice is how the agent selects questions.

\noindent\textbf{Information gain.} A belief-tracking agent choose greedily by expected information gain. For each candidate question $Q$ it computes
\begin{equation}
\begin{aligned}
\mathrm{IG}(Q)={}&H_{b_t}(\mathrm{Princess})\\
&-\sum_{a\in A} P(a\mid Q,b_t)\,H_{b_t^{a,Q}}(\mathrm{Princess}),
\end{aligned}
\label{eq:info-gain}
\end{equation}
where $H_{b}(\mathrm{Princess})$ is the entropy over which candidate holds the Princess role under belief $b$, and $A$ is the set of possible answers to $Q$. The posterior after answer $a$ to $Q$ is $b_t^{a,Q}$ from Eq.~\eqref{eq:world-update}, and $P(a\mid Q,b_t)=\sum_r b_t(r)\,P(a\mid r,Q)$ is the marginal answer probability. The agent asks the question with the highest gain. Unlike CSP4SDG \cite{Xu2025CSP4SDGCA}, which uses information gain to weight evidence when inferring roles, we use it to choose the next question. This greedy rule is a one-step-lookahead approximation of the belief-space decision rule in Eq.~\eqref{eq:opt-policy}. It suits Tofu Kingdom because the game is purely about information gathering. The Prince earns no intermediate reward, and its final payoff depends only on identifying the Princess. Reducing uncertainty about the Princess is therefore a direct proxy for value, and greedy information gain approximates the full multi-step plan at much lower cost. We formalize this with the two propositions below.

\begin{proposition}\label{prop:surrogate}
Let $f(\pi)=H_{b_0}(\mathrm{Princess})-\mathbb{E}_\pi[H_{b_T}(\mathrm{Princess})]$ be the expected entropy reduction of a question-selection policy $\pi$ after a budget of $T$ questions. If each answer depends only on the roles and the question, and $f$ is adaptive submodular, then the greedy information-gain policy $\pi_g$ is near-optimal for this surrogate among policies that may ask any $T$ questions,
\[
f(\pi_g)\ge\left(1-\tfrac{1}{e}\right)\max_\pi f(\pi).
\]
\end{proposition}
\begin{proof}[Proof sketch]
The one-step marginal gain of $f$ is exactly the information gain $\mathrm{IG}(Q)$, which is nonnegative, so $f$ is adaptive monotone. Because answers depend only on the roles and the question, each question has a fixed outcome in every realization. Adaptive submodularity then places greedy selection within a factor $(1-1/e)$ of the optimal adaptive policy \cite{golovin2011adaptive}.
\end{proof}

\begin{proposition}\label{prop:utility}
Suppose the opponent model matches the players' true answer policies, so the tracked belief is the exact posterior, and the Prince guesses by MAP. Then $U(\pi)=\mathbb{E}_\pi[\max_x b_T(\mathrm{Princess}=x)]$ is the true probability of identifying the Princess, and
\[
U(\pi)\ge 2^{-\left(H_{b_0}(\mathrm{Princess})-f(\pi)\right)},
\]
so maximizing $f$ raises a lower bound on $U$.
\end{proposition}
\begin{proof}[Proof sketch]
A MAP guess from the true posterior $b_T$ is correct with probability $\max_x b_T(\mathrm{Princess}=x)$, with expectation $U(\pi)$ under $\pi$. Since $\max_x b_T(\mathrm{Princess}=x)=2^{-H_\infty(b_T)}\ge 2^{-H_{b_T}(\mathrm{Princess})}$ for the min-entropy $H_\infty$, Jensen's inequality gives the stated bound.
\end{proof}

\noindent\textbf{LLM.} Alternatively, the agent selects questions with an LLM. When a belief is available, we serialize it into the prompt as the marginal Princess probabilities together with the most probable worlds. The LLM thus reasons over an explicit belief. When belief tracking is unavailable, the LLM reasons directly over the observation history. In both cases, the LLM is prompted to select a question that maximizes the chance of identifying the Princess.

\subsection{Final Guess}
The final design choice is how the agent makes the final guess. There are two approaches we investigate, that of a belief-tracking agent and that of a pure LLM agent. 

\noindent\textbf{MAP.} A belief-tracking agent chooses the Princess candidate by a maximum a posteriori (MAP) rule. After the final question, it takes the final belief $b_T$ over worlds and selects the player (or center card) with the highest marginal probability of being the Princess, $\hat{x}=\arg\max_{x} b_T(\mathrm{Princess}=x)$.

\noindent\textbf{LLM.} An agent without an explicit belief state cannot perform probabilistic role inference. Instead, it is given the game history and prompted to directly output its final guess. 

\subsection{Non-Prince Answer Strategies}
Inspired by the use of formal epistemic models to represent other agents' beliefs \cite{wu-etal-2025-del}, a non-Prince agent simulates the Prince's belief update under each candidate answer. It then chooses the answer that maximizes a faction-specific value function $V$. Let $Q$ be the received question and $b_t^{a,Q}$ the Prince's simulated posterior after answer $a$ from Eq.~\eqref{eq:world-update}. The agent picks $a^\star=\arg\max_{a\in A_{\mathrm{valid}}} V(a)$, where $A_{\mathrm{valid}}$ is the set of answers allowed by the faction constraint. Computing $b_t^{a,Q}$ from Eq.~\eqref{eq:world-update} requires the answering player to assume a model of the Prince's belief update, including the opponent model that Prince uses as its likelihood. A Princess-faction agent must tell the truth and needs no value function. A Queen-faction agent chooses the lie most likely to make the Prince guess the true Queen. With $j$ the player holding the Queen role in the true world,
\begin{equation}
V_{\mathrm{Queen}}(a)=b_t^{a,Q}(\mathrm{Princess}=j).
\label{eq:vqueen}
\end{equation}
An Other-faction agent tries to make the Prince guess neither the Princess nor the Queen. With $j_P$ and $j_Q$ the true Princess and Queen players, it minimizes the combined posterior on those two targets,
\begin{equation}
\begin{aligned}
V_{\mathrm{Other}}(a)={}&1-b_t^{a,Q}(\mathrm{Princess}=j_P)\\
&-b_t^{a,Q}(\mathrm{Princess}=j_Q).
\end{aligned}
\label{eq:vother}
\end{equation}

Each level of the opponent model in Section~\ref{sec:opp-model} is also a strategy a player can follow. The Prince uses a level as a likelihood to interpret answers, and a player of that level uses it to choose them. A level-0 player answers uniformly at random within its faction constraint. A level-1 or level-2 player rebuilds the belief of the Prince it targets (Section~\ref{sec:opp-model}) by replaying the public transcript. It then computes $b_t^{a,Q}$ for each candidate answer and picks the one maximizing $V_{\mathrm{Queen}}$ or $V_{\mathrm{Other}}$. We also add an LLM strategy, the answering-side counterpart of the LLM opponent model. It reads the rules, its role, and the public history, and picks the answer from $A_{\mathrm{valid}}$ most likely to steer the Prince toward its faction's goal.

\subsection{Results}

\begin{table*}[t]
\centering
\caption{Prince win rate and mean wall-clock time per game in seconds (\emph{Time}) for each Prince agent (columns) against each non-Prince answering strategy (rows). The win rate is the percentage of games in which the Prince identifies the Princess. In the \emph{Mixed} setting the non-Prince players are assigned heterogeneous strategies within a single game. Bold marks the highest Prince win rate in each row. In the rows, Sym(lv.$k$) denotes level-$k$ answerers. In the columns, it denotes the symbolic Prince with the level-$k$ opponent model, so the diagonal pairs each symbolic Prince with the opponents it models. Abbreviations: \emph{Sym} = Symbolic; \emph{NeSy} = Neuro-Symbolic.}
\label{tab:main-results}
{\small
\setlength{\tabcolsep}{2pt}
\begin{tabular}{l cc cc cc cc cc cc cc cc}
\toprule
& \multicolumn{2}{c}{LLM} & \multicolumn{2}{c}{Sym(lv.0)} & \multicolumn{2}{c}{Sym(lv.1)} & \multicolumn{2}{c}{Sym(lv.2)} & \multicolumn{2}{c}{NeSy(IG)} & \multicolumn{2}{c}{NeSy(LLM)} & \multicolumn{2}{c}{GRAIL} & \multicolumn{2}{c}{EMO} \\
\cmidrule(lr){2-3}\cmidrule(lr){4-5}\cmidrule(lr){6-7}\cmidrule(lr){8-9}\cmidrule(lr){10-11}\cmidrule(lr){12-13}\cmidrule(lr){14-15}\cmidrule(lr){16-17}
Non-Prince & Win & Time & Win & Time & Win & Time & Win & Time & Win & Time & Win & Time & Win & Time & Win & Time \\
\midrule
Sym(lv.0) & 77.8\% & 216.2s & \textbf{95.0\%} & 8.4s   & 59.0\%  & 212.5s  & 61.0\% & 1288.7s & 93.0\% & 237.8s  & 84.0\% & 230.7s  & 82.0\% & 15.0s   & 40.4\% & 433.3s  \\
Sym(lv.1) & 32.3\% & 223.8s  & 51.0\% & 9.3s    & \textbf{96.0\%} & 234.9s  & 55.0\% & 1474.8s & 46.0\% & 252.2s  & 32.0\% & 239.4s  & 24.0\% & 183.3s  & 11.3\% & 439.7s  \\
Sym(lv.2) & 48.0\% & 629.7s  & 30.0\% & 10.2s   & 58.0\% & 235.4s  & \textbf{99.0\%} & 1462.9s & 57.0\% & 241.6s  & 49.0\% & 245.1s  & 24.0\% & 15.3s   & 17.5\% & 397.4s  \\
LLM       & 63.0\% & 465.5s  & 66.0\% & 428.8s  & 63.0\% & 309.7s  & 67.0\% & 1499.8s & \textbf{82.0\%} & 324.4s  & 65.0\% & 315.4s  & 62.0\% & 104.5s  & 38.4\% & 511.9s  \\
Mixed     & 54.2\% & 306.4s  & 64.0\% & 27.3s   & 54.7\% & 248.2s  & 69.3\% & 1339.1s & \textbf{74.0\%} & 288.5s  & 58.0\% & 334.4s  & 60.7\% & 215.8s  & 36.5\% & 434.1s  \\
\bottomrule
\end{tabular}}
\end{table*}

\noindent\textbf{Setup.} We evaluate our framework on \textit{Tofu Kingdom} with six non-Prince players and one hidden card. We pair each Prince agent with each non-Prince answering strategy introduced above. We also compare against two Prince agents adapted from existing work. GRAIL \cite{Rahimirad2025BayesianSD} tracks beliefs by max-product belief propagation on a factor graph over roles, adds its LLM prior before each inference, and uses rule-based question selection. EMO \cite{yu-etal-2025-llm} refines one LLM model per opponent through two self-feedback and two global-feedback rounds and decides with chain-of-thought reasoning. All LLM components share one backbone, Qwen3.5-9B \cite{qwen3.5}. Every match-up is played over at least 100 games with roles drawn from $\rho$. Games that crash on malformed LLM output, at most four per match-up, are excluded. We report Wilson 95\% confidence intervals and test differences with a two-proportion $z$-test. We measure wall-clock time on a single machine, so the running times reported alongside the win rate include all LLM calls. For the LLM components, we choose among several prompting variants, such as adding memory of past interactions and chain-of-thought reasoning. We select the best-performing variant on a separate sweep of five-player games. Model versions, hardware, the prompting variants, and the full prompt templates are given in the supplementary material.

Table~\ref{tab:main-results} reports the Prince win rate for each match-up, i.e., the fraction of games in which the Prince correctly identifies the Princess. The first four rows are homogeneous: every non-Prince player have the same type. The last row is mixed, with two random players, two level-2 symbolic players, and two LLM players. Our NeSy (IG) agent outperforms both agents from prior work in every setting. It beats GRAIL by 11 to 33 points ($p<0.05$ in every row) and EMO by 35 to 53 points ($p<0.001$ in every row). We now read the table along the first three design choices to explain this gap, since the final guess follows once they are fixed.

\noindent\textbf{Belief tracking.} The two agents without an explicit belief, the LLM Prince and EMO, perform worse than the belief-based agents overall. EMO is the weakest agent in every setting, winning $11.3\%$ to $40.4\%$ of games. NeSy (LLM) keeps the LLM question selection of the LLM Prince but adds a symbolic belief and a MAP guess. This raises the win rate in nearly every row, but only modestly. For example, it rises from $77.8\%$ to $84.0\%$ against level-0 opponents and from $54.2\%$ to $58.0\%$ in the mixed setting. The belief pays off most once the agent plans over it, as the question-selection results below show. Taken together, an explicit posterior over roles is a better foundation than reasoning over the raw history.

\noindent\textbf{Opponent model.} NeSy (IG) and the three symbolic Princes share the belief, information-gain questions, and the MAP guess. They differ only in the opponent model, and this choice is decisive. A symbolic Prince is strongest when its opponent model matches the opponents' level, reaching $95.0\%$, $96.0\%$, and $99.0\%$ on the diagonal of the homogeneous block. This matched case is the well-specified premise of Proposition~\ref{prop:utility}, under which the tracked belief is the exact posterior. Off the diagonal the premise fails and performance collapses, for instance to $30.0\%$ for Sym(lv.0) against level-2 opponents. A fixed symbolic model therefore pays off only when the opponents' level is known in advance. The LLM opponent model is a flexible alternative. Against LLM opponents, NeSy (IG) wins $82.0\%$, while no symbolic Prince exceeds $67.0\%$. In the mixed setting, where no single model matches every player, it wins $74.0\%$, against at most $69.3\%$ for a symbolic Prince. Averaged over all five settings, NeSy (IG) wins $70.4\%$ of games, on par with the best symbolic Prince, Sym(lv.2), at $70.3\%$. It runs about five times faster, in $240$ to $320$s per game against $1300$ to $1500$s for Sym(lv.2). In summary, the LLM opponent model stays competitive across opponent types without knowing their level in advance, at a fraction of the cost of deep symbolic recursion.

\noindent\textbf{Question selection.} With the belief and the LLM opponent model fixed, greedy information gain beats LLM question selection everywhere. NeSy (IG) beats NeSy (LLM) $93.0\%$ to $84.0\%$ on level-0 opponents, $82.0\%$ to $65.0\%$ on LLM opponents ($p<0.01$), and $74.0\%$ to $58.0\%$ in the mixed setting ($p<0.05$). Information gain thus chooses better questions than the LLM when both use the same belief and likelihood. Combined with the belief, it puts NeSy (IG) ahead of the LLM Prince in every row, by 9 to 20 points ($p<0.05$ in four rows). With a matched opponent model, information gain also provably raises a lower bound on the true chance of identifying the Princess (Proposition~\ref{prop:utility}). In this case the symbolic Princes win $95.0\%$ to $99.0\%$ of games. Overall, greedy information gain is a principled way to act on the belief, and a near-optimal one when the opponent model is accurate.

\section{Cross-Game Adaptation}
The mixed row of Table~\ref{tab:main-results} confirms the cost of heterogeneous opponents, since no single fixed opponent model fits them all. Our framework addresses this by equipping the Prince with a cross-game memory of recurring opponents. This memory is a persistent strategy profile refined from the revealed roles (Figure~\ref{fig:overview}).

We study three ways to build this memory. \textbf{LLM behavior memory} follows EMO \cite{yu-etal-2025-llm} and keeps a natural-language memory of each player's observed behavior. It appends to this memory across games and feeds it to the LLM opponent model. \textbf{LLM type summary} instead prompts an LLM at the end of each game to summarize each player's strategy in a short description. The LLM opponent model receives these descriptions in later games. \textbf{Bayesian strategy profile}, developed in our framework, maintains an explicit posterior over each player's strategy profile $\theta_j$. The candidate types are the random, level-2, and LLM opponent models. The agent updates this posterior from the revealed role assignment with Eq.~\eqref{eq:profile-update} and carries it forward as the prior for the next game. 

We evaluate all three in the same mixed non-Prince setting as the last row of Table~\ref{tab:main-results}, with six players following heterogeneous but persistent strategies. The Prince plays five sequences of $G=30$ consecutive games against the same group, with the same 150 role assignments for every Prince agent. To isolate the effect of the cross-game memory, we hold belief tracking, information-gain question selection, and the MAP guess fixed. The schemes thus differ only in how they carry memory across games. Each game resamples the role assignment from $\rho$, while every player keeps its strategy profile. We compare against a memoryless Prince with the LLM opponent model that treats each game independently. 

\begin{figure}[t]
    \centering
    \includegraphics[width=\columnwidth]{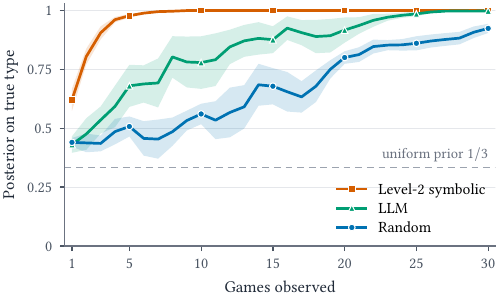}
    \caption{Posterior probability that the Bayesian strategy profile places on each opponent's true strategy type in the mixed setting. Lines show the mean over the five 30-game sequences and bands the standard error.}
    \label{fig:overall}
    \Description{Line chart of the posterior probability that the Bayesian strategy profile assigns to each opponent's true strategy type, plotted against the number of games observed from 1 to 30, with shaded standard-error bands. A dashed line marks the uniform prior of one third. The level-2 symbolic opponent's curve rises from about 0.6 to nearly 1 within five games. The LLM opponent's curve climbs more slowly and reaches about 1 by game 26. The random opponent's curve rises slowest, from about 0.44 to about 0.92 at game 30.}
\end{figure}

On these games the memoryless Prince wins $65.3\%$. The two LLM memories leave it nearly unchanged, with raw behavior memory at $69.7\%$ and type-summary memory at $64.6\%$. The Bayesian strategy profile instead lifts the win rate by 22 points to $87.3\%$ ($95\%$ Wilson CI $81.1$--$91.7$). It is ahead of the memoryless Prince in all five sequences ($p<0.001$). In the last ten games of each sequence it leads the memoryless Prince by 30 points ($90\%$ against $60\%$, $p<0.001$). Figure~\ref{fig:overall} shows why the Bayesian profile works. As more games are observed, its posterior places increasing mass on each opponent's true type, rising from the uniform $1/3$ prior toward one. This growing certainty about each opponent's type drives the win-rate gain, which the two LLM-based memories cannot provide without a calibrated type posterior.

\noindent\textbf{Unseen opponent strategy.} The profile's types cover every opponent in the mixed group. As a pilot check of robustness, we replace a level-2 opponent with a level-1 opponent, whose model is not among the types. We then replay the same 150 games with identical roles. The Bayesian strategy profile still wins $80.7\%$ of games ($121/150$, $95\%$ Wilson CI $73.6$--$86.2$). This compares with $87.3\%$ when every type is covered and $65.3\%$ for the memoryless Prince against the original group. The profile assigns the unseen level-1 opponent to its closest type level-2 with posterior $0.68$ after five games and $0.97$ after ten. Overall, the Bayesian strategy profile degrades gracefully when some opponents fall outside its type set, in line with the robustness of type-based methods to inaccurate types \cite{albrecht2016belief}.

\section{Generalization to The Resistance}
\label{sec:resistance}

We next apply the framework to The Resistance, a six-player social deduction game with two hidden spies. In each round a leader proposes a mission team, all players vote on it, and the approved team plays secret success or fail cards. We use the environment of GRAIL \cite{Rahimirad2025BayesianSD}, in which a mission reveals only whether it succeeded. Unlike in Tofu Kingdom, the payoff depends on winning missions rather than on identifying a single role.

\noindent\textbf{Instantiation.} The controlled agent $i$ is always a member of the Resistance, as in the setting of GRAIL. The hidden role assignment $r$ is which two of the other five players are spies, giving $\binom{5}{2}=10$ worlds with a uniform prior $\rho$. The public configuration $c_t$ records the proposed teams, the votes, and the mission outcomes so far. The agent acts by proposing teams and voting, and its utility $u_i$ is $1$ if the Resistance wins and $0$ otherwise. Each public action, including every vote, multiplies the belief by the actor's likelihood $m_j$. A mission outcome depends on the secret cards of the spies on the team, so it enters the filter of Eq.~\eqref{eq:role-filter} through the transition $\mathcal{T}$.

\noindent\textbf{Action selection.} The agent scores each proposal and vote as $V(a)+\lambda\,\mathrm{IG}(a)$, combining its utility with information gathering. Here $V(a)$ is the expected utility after $a$, the probability of winning computed backward from the final mission score under the current belief. The term $\mathrm{IG}(a)$ is the expected information gain about the spies. The weight $\lambda$ starts at $0.5$, shrinks as the current mission becomes decisive, and reaches zero when each side has won two missions. The agent thus trades win probability for information only when it can afford to.

\noindent\textbf{Setup.} Besides the controlled agent, each table seats one LLM agent, two level-2 strategic agents, and two random agents. A level-2 agent scores proposals, votes, and mission cards with the same value-plus-information rule, adds a cost for looking like a spy, and treats the other players as level-1. The Bayesian profile models it with a softmax over these scores. We run six trials of 30 games, rotating the seats by one position between trials. All conditions play the same spy assignments. We compare two versions of our agent, one with the LLM likelihood, which starts every game afresh, and one with the Bayesian strategy profile. The baseline is GRAIL's Graph Only variant with its factor-graph belief. All LLM components use Qwen3.5-9B \cite{qwen3.5}. We exclude games that crashed on malformed LLM output, 21, 17, and 6 of 180 for the three agents respectively.

\begin{table}[t]
\centering
\caption{Results on The Resistance over six trials of 30 games. Win rate is the controlled agent's win rate with $95\%$ Wilson intervals. Identity accuracy is the share of other players whose role the agent judges correctly after each game. LLM calls are per game and include those of the LLM opponent.}
\label{tab:resistance}
{\small
\setlength{\tabcolsep}{4pt}
\begin{tabular}{lccc}
\toprule
Agent & Win rate & Identity & LLM calls \\
\midrule
GRAIL (Graph Only) & 43.7\% [36.5, 51.1] & 72.9\% & 23 \\
Ours, LLM likelihood & 50.3\% [42.6, 58.0] & 75.9\% & 194 \\
Ours, Bayes profile & \textbf{62.0\%} [54.3, 69.1] & \textbf{86.6\%} & 180 \\
\bottomrule
\end{tabular}}
\end{table}

\noindent\textbf{Results.} Table~\ref{tab:resistance} repeats the pattern of Tofu Kingdom. With the LLM likelihood, our agent wins $50.3\%$ of games and beats GRAIL in all six trials. Adding the Bayesian strategy profile raises the win rate to $62.0\%$, above both the memoryless agent ($p<0.05$) and GRAIL ($p<0.001$). Counting crashed games as losses keeps this ordering, with the profile at $56.1\%$ against $44.4\%$ and $42.2\%$ ($p<0.05$ against both). The profile also judges roles most accurately, $86.6\%$ against $75.9\%$ and $72.9\%$.

\section{Conclusion}

In this work we formulate social deduction games as partially observable stochastic games. Taking the perspective of a single controlled agent, we reduce them to a belief-space POMDP over the hidden roles, which unifies role inference, opponent modeling, and action selection. Our neuro-symbolic agent uses an LLM as a commonsense opponent model whose single likelihood drives both the symbolic belief update and belief-space planning. This gives a principled way to integrate LLMs with symbolic reasoning in social deduction games for both inference and action selection. The same framework covers both Tofu Kingdom, whose payoff is identifying a role, and The Resistance, whose payoff is winning missions. In both games, our agent outperforms existing agents. Planning over its explicit belief selects better actions than an LLM given the same belief. Its LLM opponent model stays competitive across opponent types without knowing their strategies in advance, at a fraction of the cost of deep symbolic recursion. Over repeated games, a Bayesian profile of each player, updated from the revealed roles, brings large further gains in both games. It also keeps most of this gain when some opponents fall outside its type set. Overall, neither language reasoning nor symbolic reasoning alone is enough. Our integration combines the commonsense knowledge of an LLM with the rigor of symbolic belief-space planning. It offers a template for future agents that must reason and act on uncertain and unreliable information, in games and beyond. Future work includes Avalon with free discussion and play against humans, whose behavior the LLM opponent model already draws on.






\bibliographystyle{ACM-Reference-Format}
\bibliography{aaai2027}


\begin{thebibliography}{29}


\ifx \showCODEN    \undefined \def \showCODEN     #1{\unskip}     \fi
\ifx \showISBNx    \undefined \def \showISBNx     #1{\unskip}     \fi
\ifx \showISBNxiii \undefined \def \showISBNxiii  #1{\unskip}     \fi
\ifx \showISSN     \undefined \def \showISSN      #1{\unskip}     \fi
\ifx \showLCCN     \undefined \def \showLCCN      #1{\unskip}     \fi
\ifx \shownote     \undefined \def \shownote      #1{#1}          \fi
\ifx \showarticletitle \undefined \def \showarticletitle #1{#1}   \fi
\ifx \showURL      \undefined \def \showURL       {\relax}        \fi
\providecommand\bibfield[2]{#2}
\providecommand\bibinfo[2]{#2}
\providecommand\natexlab[1]{#1}
\providecommand\showeprint[2][]{arXiv:#2}

\bibitem[Albrecht et~al\mbox{.}(2016)]%
        {albrecht2016belief}
\bibfield{author}{\bibinfo{person}{Stefano~V. Albrecht},
  \bibinfo{person}{Jacob~W. Crandall}, {and} \bibinfo{person}{Subramanian
  Ramamoorthy}.} \bibinfo{year}{2016}\natexlab{}.
\newblock \showarticletitle{Belief and Truth in Hypothesised Behaviours}.
\newblock \bibinfo{journal}{\emph{Artificial Intelligence}}
  \bibinfo{volume}{235} (\bibinfo{year}{2016}), \bibinfo{pages}{63--94}.
\newblock
\href{https://doi.org/10.1016/j.artint.2016.02.004}{doi:\nolinkurl{10.1016/j.artint.2016.02.004}}


\bibitem[Albrecht and Ramamoorthy(2013)]%
        {albrecht2013hba}
\bibfield{author}{\bibinfo{person}{Stefano~V. Albrecht} {and}
  \bibinfo{person}{Subramanian Ramamoorthy}.} \bibinfo{year}{2013}\natexlab{}.
\newblock \showarticletitle{A Game-Theoretic Model and Best-Response Learning
  Method for Ad Hoc Coordination in Multiagent Systems}. In
  \bibinfo{booktitle}{\emph{Proceedings of the 12th International Conference on
  Autonomous Agents and Multiagent Systems (AAMAS)}}.
\newblock
\shownote{Extended abstract}.
\newblock


\bibitem[Albrecht and Stone(2018)]%
        {albrecht2018survey}
\bibfield{author}{\bibinfo{person}{Stefano~V. Albrecht} {and}
  \bibinfo{person}{Peter Stone}.} \bibinfo{year}{2018}\natexlab{}.
\newblock \showarticletitle{Autonomous Agents Modelling Other Agents: A
  Comprehensive Survey and Open Problems}.
\newblock \bibinfo{journal}{\emph{Artificial Intelligence}}
  \bibinfo{volume}{258} (\bibinfo{year}{2018}), \bibinfo{pages}{66--95}.
\newblock


\bibitem[Camerer et~al\mbox{.}(2004)]%
        {10.1162/0033553041502225}
\bibfield{author}{\bibinfo{person}{Colin~F. Camerer}, \bibinfo{person}{Teck-Hua
  Ho}, {and} \bibinfo{person}{Juin-Kuan Chong}.}
  \bibinfo{year}{2004}\natexlab{}.
\newblock \showarticletitle{A Cognitive Hierarchy Model of Games*}.
\newblock \bibinfo{journal}{\emph{The Quarterly Journal of Economics}}
  \bibinfo{volume}{119}, \bibinfo{number}{3} (\bibinfo{date}{Aug.}
  \bibinfo{year}{2004}), \bibinfo{pages}{861--898}.
\newblock
\showISSN{0033-5533}
\href{https://doi.org/10.1162/0033553041502225}{doi:\nolinkurl{10.1162/0033553041502225}}


\bibitem[Choudhury et~al\mbox{.}(2026)]%
        {choudhury2026bedllm}
\bibfield{author}{\bibinfo{person}{Deepro Choudhury}, \bibinfo{person}{Sinead
  Williamson}, \bibinfo{person}{Adam Goli{\'n}ski}, \bibinfo{person}{Ning
  Miao}, \bibinfo{person}{Freddie Bickford~Smith}, \bibinfo{person}{Michael
  Kirchhof}, \bibinfo{person}{Yizhe Zhang}, {and} \bibinfo{person}{Tom
  Rainforth}.} \bibinfo{year}{2026}\natexlab{}.
\newblock \showarticletitle{{BED-LLM}: Intelligent Information Gathering with
  {LLMs} and Bayesian Experimental Design}. In
  \bibinfo{booktitle}{\emph{International Conference on Learning
  Representations (ICLR)}}.
\newblock


\bibitem[Eger and Martens(2017)]%
        {10.5555/3505326.3505331}
\bibfield{author}{\bibinfo{person}{Markus Eger} {and} \bibinfo{person}{Chris
  Martens}.} \bibinfo{year}{2017}\natexlab{}.
\newblock \showarticletitle{Practical specification of belief manipulation in
  games}. In \bibinfo{booktitle}{\emph{Proceedings of the Thirteenth AAAI
  Conference on Artificial Intelligence and Interactive Digital Entertainment}}
  (Little Cottonwood Canyon, Utah, USA) \emph{(\bibinfo{series}{AIIDE'17})}.
  \bibinfo{publisher}{AAAI Press}, Article \bibinfo{articleno}{5},
  \bibinfo{numpages}{7}~pages.
\newblock
\showISBNx{978-1-57735-791-9}


\bibitem[Eger and Martens(2018)]%
        {10.5555/3505378.3505382}
\bibfield{author}{\bibinfo{person}{Markus Eger} {and} \bibinfo{person}{Chris
  Martens}.} \bibinfo{year}{2018}\natexlab{}.
\newblock \showarticletitle{Keeping the story straight: a comparison of
  commitment strategies for a social deduction game}. In
  \bibinfo{booktitle}{\emph{Proceedings of the Fourteenth AAAI Conference on
  Artificial Intelligence and Interactive Digital Entertainment}} (Edmonton,
  Alberta, Canada) \emph{(\bibinfo{series}{AIIDE'18})}.
  \bibinfo{publisher}{AAAI Press}, Article \bibinfo{articleno}{4},
  \bibinfo{numpages}{7}~pages.
\newblock
\showISBNx{978-1-57735-804-6}


\bibitem[Gmytrasiewicz and Doshi(2005)]%
        {gmytrasiewicz2005ipomdp}
\bibfield{author}{\bibinfo{person}{Piotr~J. Gmytrasiewicz} {and}
  \bibinfo{person}{Prashant Doshi}.} \bibinfo{year}{2005}\natexlab{}.
\newblock \showarticletitle{A Framework for Sequential Planning in Multi-Agent
  Settings}.
\newblock \bibinfo{journal}{\emph{Journal of Artificial Intelligence Research}}
   \bibinfo{volume}{24} (\bibinfo{year}{2005}), \bibinfo{pages}{49--79}.
\newblock
\href{https://doi.org/10.1613/jair.1579}{doi:\nolinkurl{10.1613/jair.1579}}


\bibitem[Golovin and Krause(2011)]%
        {golovin2011adaptive}
\bibfield{author}{\bibinfo{person}{Daniel Golovin} {and}
  \bibinfo{person}{Andreas Krause}.} \bibinfo{year}{2011}\natexlab{}.
\newblock \showarticletitle{Adaptive Submodularity: Theory and Applications in
  Active Learning and Stochastic Optimization}.
\newblock \bibinfo{journal}{\emph{Journal of Artificial Intelligence Research}}
   \bibinfo{volume}{42} (\bibinfo{year}{2011}), \bibinfo{pages}{427--486}.
\newblock
\href{https://doi.org/10.1613/jair.3278}{doi:\nolinkurl{10.1613/jair.3278}}


\bibitem[Guo et~al\mbox{.}(2023)]%
        {guo2023suspicion}
\bibfield{author}{\bibinfo{person}{Jiaxian Guo}, \bibinfo{person}{Bo Yang},
  \bibinfo{person}{Paul Yoo}, \bibinfo{person}{Bill~Yuchen Lin},
  \bibinfo{person}{Yusuke Iwasawa}, {and} \bibinfo{person}{Yutaka Matsuo}.}
  \bibinfo{year}{2023}\natexlab{}.
\newblock \bibinfo{title}{Suspicion-Agent: Playing Imperfect Information Games
  with Theory of Mind Aware {GPT-4}}.
\newblock
\showeprint[arxiv]{2309.17277}~[cs.AI]
\urldef\tempurl%
\url{https://arxiv.org/abs/2309.17277}
\showURL{%
\tempurl}


\bibitem[Hu et~al\mbox{.}(2024)]%
        {hu2024uot}
\bibfield{author}{\bibinfo{person}{Zhiyuan Hu}, \bibinfo{person}{Chumin Liu},
  \bibinfo{person}{Xidong Feng}, \bibinfo{person}{Yilun Zhao},
  \bibinfo{person}{See-Kiong Ng}, \bibinfo{person}{Anh~Tuan Luu},
  \bibinfo{person}{Junxian He}, \bibinfo{person}{Pang~Wei Koh}, {and}
  \bibinfo{person}{Bryan Hooi}.} \bibinfo{year}{2024}\natexlab{}.
\newblock \showarticletitle{Uncertainty of Thoughts: Uncertainty-Aware Planning
  Enhances Information Seeking in Large Language Models}. In
  \bibinfo{booktitle}{\emph{Advances in Neural Information Processing Systems
  37 (NeurIPS)}}.
\newblock


\bibitem[Jin et~al\mbox{.}(2024)]%
        {jin2024mmtom}
\bibfield{author}{\bibinfo{person}{Chuanyang Jin}, \bibinfo{person}{Yutong Wu},
  \bibinfo{person}{Jing Cao}, \bibinfo{person}{Jiannan Xiang},
  \bibinfo{person}{Yen-Ling Kuo}, \bibinfo{person}{Zhiting Hu},
  \bibinfo{person}{Tomer Ullman}, \bibinfo{person}{Antonio Torralba},
  \bibinfo{person}{Joshua Tenenbaum}, {and} \bibinfo{person}{Tianmin Shu}.}
  \bibinfo{year}{2024}\natexlab{}.
\newblock \showarticletitle{{MMToM-QA}: Multimodal Theory of Mind Question
  Answering}. In \bibinfo{booktitle}{\emph{Proceedings of the 62nd Annual
  Meeting of the Association for Computational Linguistics (Volume 1: Long
  Papers)}}. \bibinfo{pages}{16077--16102}.
\newblock


\bibitem[Kripke(1963)]%
        {Kripke1963-KRISCO}
\bibfield{author}{\bibinfo{person}{Saul Kripke}.}
  \bibinfo{year}{1963}\natexlab{}.
\newblock \showarticletitle{Semantical Considerations on Modal Logic}.
\newblock \bibinfo{journal}{\emph{Acta Philosophica Fennica}}
  \bibinfo{volume}{16} (\bibinfo{year}{1963}), \bibinfo{pages}{83--94}.
\newblock


\bibitem[Lan et~al\mbox{.}(2024)]%
        {lan2024llm}
\bibfield{author}{\bibinfo{person}{Yihuai Lan}, \bibinfo{person}{Zhiqiang Hu},
  \bibinfo{person}{Lei Wang}, \bibinfo{person}{Yang Wang},
  \bibinfo{person}{Deheng Ye}, \bibinfo{person}{Peilin Zhao},
  \bibinfo{person}{Ee-Peng Lim}, \bibinfo{person}{Hui Xiong}, {and}
  \bibinfo{person}{Hao Wang}.} \bibinfo{year}{2024}\natexlab{}.
\newblock \showarticletitle{{LLM}-Based Agent Society Investigation:
  Collaboration and Confrontation in {Avalon} Gameplay}. In
  \bibinfo{booktitle}{\emph{Proceedings of the 2024 Conference on Empirical
  Methods in Natural Language Processing}}. \bibinfo{pages}{128--145}.
\newblock
\urldef\tempurl%
\url{https://aclanthology.org/2024.emnlp-main.7/}
\showURL{%
\tempurl}


\bibitem[Light et~al\mbox{.}(2023)]%
        {Light2023AvalonBenchEL}
\bibfield{author}{\bibinfo{person}{Jonathan Light}, \bibinfo{person}{Min Cai},
  \bibinfo{person}{Sheng Shen}, {and} \bibinfo{person}{Ziniu Hu}.}
  \bibinfo{year}{2023}\natexlab{}.
\newblock \showarticletitle{{AvalonBench}: Evaluating {LLMs} Playing the Game
  of {Avalon}}.
\newblock
\urldef\tempurl%
\url{https://api.semanticscholar.org/CorpusID:265302489}
\showURL{%
\tempurl}


\bibitem[{Qwen Team}(2026)]%
        {qwen3.5}
\bibfield{author}{\bibinfo{person}{{Qwen Team}}.}
  \bibinfo{year}{2026}\natexlab{}.
\newblock \bibinfo{title}{{Qwen3.5}: Towards Native Multimodal Agents}.
\newblock \bibinfo{howpublished}{\url{https://qwen.ai/blog?id=qwen3.5}}.
\newblock
\shownote{Accessed: 2026-05-03}.
\newblock
\urldef\tempurl%
\url{https://qwen.ai/blog?id=qwen3.5}
\showURL{%
\tempurl}


\bibitem[Rahimirad et~al\mbox{.}(2025)]%
        {Rahimirad2025BayesianSD}
\bibfield{author}{\bibinfo{person}{Shahab Rahimirad}, \bibinfo{person}{Guven
  Gergerli}, \bibinfo{person}{Lucia Romero}, \bibinfo{person}{Angela Qian},
  \bibinfo{person}{Matthew~Lyle Olson}, \bibinfo{person}{Simon Stepputtis},
  {and} \bibinfo{person}{Joseph Campbell}.} \bibinfo{year}{2025}\natexlab{}.
\newblock \showarticletitle{{Bayesian} Social Deduction with Graph-Informed
  Language Models}.
\newblock \bibinfo{journal}{\emph{ArXiv}}  \bibinfo{volume}{abs/2506.17788}
  (\bibinfo{year}{2025}).
\newblock
\urldef\tempurl%
\url{https://api.semanticscholar.org/CorpusID:280000460}
\showURL{%
\tempurl}


\bibitem[Schwartz et~al\mbox{.}(2022)]%
        {schwartz2022online}
\bibfield{author}{\bibinfo{person}{Jonathon Schwartz}, \bibinfo{person}{Ruijia
  Zhou}, {and} \bibinfo{person}{Hanna Kurniawati}.}
  \bibinfo{year}{2022}\natexlab{}.
\newblock \showarticletitle{Online Planning for Interactive-{POMDP}s using
  Nested Monte Carlo Tree Search}. In \bibinfo{booktitle}{\emph{2022 {IEEE/RSJ}
  International Conference on Intelligent Robots and Systems (IROS)}}.
  \bibinfo{pages}{8770--8777}.
\newblock
\href{https://doi.org/10.1109/IROS47612.2022.9981713}{doi:\nolinkurl{10.1109/IROS47612.2022.9981713}}


\bibitem[Serrino et~al\mbox{.}(2019)]%
        {10.5555/3454287.3454400}
\bibfield{author}{\bibinfo{person}{Jack Serrino}, \bibinfo{person}{Max
  Kleiman-Weiner}, \bibinfo{person}{David~C. Parkes}, {and}
  \bibinfo{person}{Joshua~B. Tenenbaum}.} \bibinfo{year}{2019}\natexlab{}.
\newblock \bibinfo{booktitle}{\emph{Finding friend and foe in multi-agent
  games}}.
\newblock \bibinfo{publisher}{Curran Associates Inc.}, \bibinfo{address}{Red
  Hook, NY, USA}.
\newblock


\bibitem[Southey et~al\mbox{.}(2005)]%
        {southey2005bayes}
\bibfield{author}{\bibinfo{person}{Finnegan Southey}, \bibinfo{person}{Michael
  Bowling}, \bibinfo{person}{Bryce Larson}, \bibinfo{person}{Carmelo Piccione},
  \bibinfo{person}{Neil Burch}, \bibinfo{person}{Darse Billings}, {and}
  \bibinfo{person}{Chris Rayner}.} \bibinfo{year}{2005}\natexlab{}.
\newblock \showarticletitle{Bayes' Bluff: Opponent Modelling in Poker}. In
  \bibinfo{booktitle}{\emph{Proceedings of the Twenty-First Conference on
  Uncertainty in Artificial Intelligence (UAI)}}. \bibinfo{pages}{550--558}.
\newblock


\bibitem[Wang et~al\mbox{.}(2023)]%
        {Wang2023AvalonsGO}
\bibfield{author}{\bibinfo{person}{Shenzhi Wang}, \bibinfo{person}{Chang Liu},
  \bibinfo{person}{Zilong Zheng}, \bibinfo{person}{Siyuan Qi},
  \bibinfo{person}{Shuo Chen}, \bibinfo{person}{Qisen Yang},
  \bibinfo{person}{Andrew Zhao}, \bibinfo{person}{Chaofei Wang},
  \bibinfo{person}{Shiji Song}, {and} \bibinfo{person}{Gao Huang}.}
  \bibinfo{year}{2023}\natexlab{}.
\newblock \showarticletitle{{Avalon}'s Game of Thoughts: Battle Against
  Deception through Recursive Contemplation}.
\newblock \bibinfo{journal}{\emph{ArXiv}}  \bibinfo{volume}{abs/2310.01320}
  (\bibinfo{year}{2023}).
\newblock
\urldef\tempurl%
\url{https://api.semanticscholar.org/CorpusID:263605971}
\showURL{%
\tempurl}


\bibitem[Wu et~al\mbox{.}(2025)]%
        {wu-etal-2025-del}
\bibfield{author}{\bibinfo{person}{Yuheng Wu}, \bibinfo{person}{Jianwen Xie},
  \bibinfo{person}{Denghui Zhang}, {and} \bibinfo{person}{Zhaozhuo Xu}.}
  \bibinfo{year}{2025}\natexlab{}.
\newblock \showarticletitle{{DEL}-{T}o{M}: Inference-Time Scaling for
  Theory-of-Mind Reasoning via Dynamic Epistemic Logic}. In
  \bibinfo{booktitle}{\emph{Proceedings of the 2025 Conference on Empirical
  Methods in Natural Language Processing}},
  \bibfield{editor}{\bibinfo{person}{Christos Christodoulopoulos},
  \bibinfo{person}{Tanmoy Chakraborty}, \bibinfo{person}{Carolyn Rose}, {and}
  \bibinfo{person}{Violet Peng}} (Eds.). \bibinfo{publisher}{Association for
  Computational Linguistics}, \bibinfo{address}{Suzhou, China},
  \bibinfo{pages}{11383--11397}.
\newblock
\showISBNx{979-8-89176-332-6}
\href{https://doi.org/10.18653/v1/2025.emnlp-main.573}{doi:\nolinkurl{10.18653/v1/2025.emnlp-main.573}}


\bibitem[Xu et~al\mbox{.}(2026)]%
        {Xu2025CSP4SDGCA}
\bibfield{author}{\bibinfo{person}{Kaijie Xu}, \bibinfo{person}{Fandi Meng},
  \bibinfo{person}{Clark Verbrugge}, {and} \bibinfo{person}{Simon~M. Lucas}.}
  \bibinfo{year}{2026}\natexlab{}.
\newblock \showarticletitle{{CSP4SDG}: Constraint and Information-Theory Based
  Role Identification in Social Deduction Games with {LLM}-Enhanced Inference}.
  In \bibinfo{booktitle}{\emph{Proceedings of the AAAI Conference on Artificial
  Intelligence}}, Vol.~\bibinfo{volume}{40}. \bibinfo{pages}{14380--14387}.
\newblock
\href{https://doi.org/10.1609/aaai.v40i17.38453}{doi:\nolinkurl{10.1609/aaai.v40i17.38453}}


\bibitem[Xu et~al\mbox{.}(2024)]%
        {xu2024language}
\bibfield{author}{\bibinfo{person}{Zelai Xu}, \bibinfo{person}{Chao Yu},
  \bibinfo{person}{Fei Fang}, \bibinfo{person}{Yu Wang}, {and}
  \bibinfo{person}{Yi Wu}.} \bibinfo{year}{2024}\natexlab{}.
\newblock \showarticletitle{Language Agents with Reinforcement Learning for
  Strategic Play in the {Werewolf} Game}. In
  \bibinfo{booktitle}{\emph{Proceedings of the 41st International Conference on
  Machine Learning}} \emph{(\bibinfo{series}{Proceedings of Machine Learning
  Research}, Vol.~\bibinfo{volume}{235})}. \bibinfo{pages}{55434--55464}.
\newblock
\urldef\tempurl%
\url{https://proceedings.mlr.press/v235/xu24ad.html}
\showURL{%
\tempurl}


\bibitem[Yang et~al\mbox{.}(2025)]%
        {10.24963/ijcai.2025/1195}
\bibfield{author}{\bibinfo{person}{Xiao-Wen Yang}, \bibinfo{person}{Jie-Jing
  Shao}, \bibinfo{person}{Lan-Zhe Guo}, \bibinfo{person}{Bo-Wen Zhang},
  \bibinfo{person}{Zhi Zhou}, \bibinfo{person}{Lin-Han Jia},
  \bibinfo{person}{Wang-Zhou Dai}, {and} \bibinfo{person}{Yu-Feng Li}.}
  \bibinfo{year}{2025}\natexlab{}.
\newblock \showarticletitle{Neuro-symbolic artificial intelligence: towards
  improving the reasoning abilities of large language models}. In
  \bibinfo{booktitle}{\emph{Proceedings of the Thirty-Fourth International
  Joint Conference on Artificial Intelligence}} (Montreal, Canada)
  \emph{(\bibinfo{series}{IJCAI '25})}. Article \bibinfo{articleno}{1195},
  \bibinfo{numpages}{9}~pages.
\newblock
\showISBNx{978-1-956792-06-5}
\href{https://doi.org/10.24963/ijcai.2025/1195}{doi:\nolinkurl{10.24963/ijcai.2025/1195}}


\bibitem[Yu et~al\mbox{.}(2025)]%
        {yu-etal-2025-llm}
\bibfield{author}{\bibinfo{person}{XiaoPeng Yu}, \bibinfo{person}{Wanpeng
  Zhang}, {and} \bibinfo{person}{Zongqing Lu}.}
  \bibinfo{year}{2025}\natexlab{}.
\newblock \showarticletitle{{LLM}-Based Explicit Models of Opponents for
  Multi-Agent Games}. In \bibinfo{booktitle}{\emph{Proceedings of the 2025
  Conference of the Nations of the Americas Chapter of the Association for
  Computational Linguistics: Human Language Technologies (NAACL)}}.
\newblock
\urldef\tempurl%
\url{https://aclanthology.org/2025.naacl-long.41/}
\showURL{%
\tempurl}


\bibitem[Zhang et~al\mbox{.}(2025a)]%
        {zhang2025autotom}
\bibfield{author}{\bibinfo{person}{Zhining Zhang}, \bibinfo{person}{Chuanyang
  Jin}, \bibinfo{person}{Mung~Yao Jia}, \bibinfo{person}{Shunchi Zhang}, {and}
  \bibinfo{person}{Tianmin Shu}.} \bibinfo{year}{2025}\natexlab{a}.
\newblock \showarticletitle{{AutoToM}: Scaling Model-based Mental Inference via
  Automated Agent Modeling}. In \bibinfo{booktitle}{\emph{Advances in Neural
  Information Processing Systems 38 (NeurIPS)}}.
\newblock


\bibitem[Zhang et~al\mbox{.}(2025b)]%
        {zhang2025dvm}
\bibfield{author}{\bibinfo{person}{Zheng Zhang}, \bibinfo{person}{Yihuai Lan},
  \bibinfo{person}{Yangsen Chen}, \bibinfo{person}{Lei Wang},
  \bibinfo{person}{Xiang Wang}, {and} \bibinfo{person}{Hao Wang}.}
  \bibinfo{year}{2025}\natexlab{b}.
\newblock \showarticletitle{{DVM}: Towards Controllable {LLM} Agents in Social
  Deduction Games}. In \bibinfo{booktitle}{\emph{Proceedings of the IEEE
  International Conference on Acoustics, Speech and Signal Processing
  (ICASSP)}}.
\newblock
\urldef\tempurl%
\url{https://arxiv.org/abs/2501.06695}
\showURL{%
\tempurl}


\bibitem[Zhang et~al\mbox{.}(2025c)]%
        {Zhang2025MultiMindEW}
\bibfield{author}{\bibinfo{person}{Zheng Zhang}, \bibinfo{person}{Nuoqian
  Xiao}, \bibinfo{person}{Qi Chai}, \bibinfo{person}{Deheng Ye}, {and}
  \bibinfo{person}{Hao Wang}.} \bibinfo{year}{2025}\natexlab{c}.
\newblock \showarticletitle{{MultiMind}: Enhancing {Werewolf} Agents with
  Multimodal Reasoning and Theory of Mind}.
\newblock \bibinfo{journal}{\emph{Proceedings of the 33rd ACM International
  Conference on Multimedia}} (\bibinfo{year}{2025}).
\newblock
\urldef\tempurl%
\url{https://api.semanticscholar.org/CorpusID:278129633}
\showURL{%
\tempurl}


\end{thebibliography}


\end{document}